\pdfoutput=1
\documentclass[sigconf,natbib=true,nonacm]{acmart}

\AtBeginDocument{%
  }

\usepackage{booktabs}
\usepackage{multirow}
\usepackage{array}
\usepackage{colortbl}
\usepackage{pifont}
\usepackage{microtype}
\usepackage{amsmath}
\usepackage{balance}
\usepackage{dblfloatfix}
\usepackage[normalem]{ulem}

\definecolor{emtint}{RGB}{236,244,251}
\definecolor{hdrtint}{RGB}{242,244,247}
\definecolor{fourbtint}{RGB}{253,246,236}
\definecolor{emblu}{RGB}{21,67,107}
\definecolor{emorg}{RGB}{140,69,8}
\definecolor{errred}{RGB}{158,34,30}
\definecolor{errbg}{RGB}{252,235,234}
\definecolor{okgrn}{RGB}{20,98,50}
\definecolor{okbg}{RGB}{233,247,237}

\newcommand{\cmark}{\textcolor{okgrn}{\ding{51}}}
\newcommand{\xmark}{\textcolor{errred}{\ding{55}}}
\newcommand{\tagblu}[1]{{\setlength{\fboxsep}{1.3pt}\colorbox{emtint}{\textcolor{emblu}{\textbf{\sffamily\fontsize{7.0pt}{7.6pt}\selectfont #1}}}}}
\newcommand{\tagorg}[1]{{\setlength{\fboxsep}{1.3pt}\colorbox{fourbtint}{\textcolor{emorg}{\textbf{\sffamily\fontsize{7.0pt}{7.6pt}\selectfont #1}}}}}
\newcommand{\hlerr}[1]{{\setlength{\fboxsep}{1.0pt}\colorbox{errbg}{\textcolor{errred}{\textbf{#1}}}}}
\newcommand{\hlok}[1]{{\setlength{\fboxsep}{1.0pt}\colorbox{okbg}{\textcolor{okgrn}{\textbf{#1}}}}}

\newcommand{\sysname}{EasyMem}
\newcommand{\iraw}{\mathcal{I}_{\mathrm{raw}}}
\newcommand{\ianc}{\mathcal{I}_{\mathrm{anc}}}
\newcommand{\smvf}{S_{\mathrm{MVF}}}
\newcommand{\sig}{\rlap{$^\dagger$}}
\newcommand{\na}[1][2.1em]{\makebox[#1][c]{--}}

\makeatletter\@beginparpenalty=10000\makeatother
\begin{document}

\title{\sysname{}: Making Long-Term Conversational Memory Easier for Smaller Language Models}

\author{Beichen Huang, Zongxi Li, Haoran Xie}
\affiliation{%
  \institution{Division of Artificial Intelligence, Lingnan University, Hong Kong SAR\\[2pt]
  \textnormal{\small Code: \url{https://github.com/Beichen-Hg/EasyMem}}\vspace{-7pt}}
  \country{}
}
\renewcommand{\shortauthors}{Huang, Li, and Xie}

\begin{abstract}
Existing conversational memory architectures rely heavily on strong LLMs for history rewriting, retrieval planning, and exact reasoning.
This dependence creates a sharp mismatch when one smaller local model must handle both memory construction and question answering.
Across ten settings spanning three open-weight families, five published memory systems underperform raw-turn retrieval in 39 of 50 comparisons, including 13 of 15 at compact 1.7B--4B scales.
We introduce \textbf{\sysname{}}, which keeps bounded semantic interpretation in the local model while shifting verbatim storage, retrieval control, and formal verification to deterministic modules.
\sysname{} stores all turns verbatim alongside selective human-turn anchors, fuses both views without LLM planning, and combines a one-token semantic router with deterministic temporal alignment, participant scoping, and conditional symbolic verification.
Across all ten settings, \sysname{} improves over raw-turn retrieval by 2.2--13.2 percentage points and leads each setting's strongest external temporal baseline by 5.3--24.8 points, reaching up to 84.6\% on LoCoMo and 81.8\% on LongMemEval-S.
Even at compact scale, end-to-end \texttt{Qwen3-4B} reaches 81.3\% and 74.6\%, beating every evaluated 8B external baseline.
\end{abstract}



\maketitle

\section{Introduction}
\label{sec:intro}

Conversational assistants increasingly operate over multi-week histories~\cite{msc2022,maharana-etal-2024-evaluating,longmemeval2024,mtrag2025}, where full-history prompting exceeds latency budgets and induces context dilution~\cite{lostmiddle2024,longbench2024,contextutil2025,dai2026denoising}.
Practical agents therefore index dialogue offline into external memory~\cite{rag2020,generativeagents2023}.
Existing architectures entrust heavy generative duties to the LLM: summary and fact stores such as Mem0~\cite{mem02025}, LightMem~\cite{lightmem2025}, SeCom~\cite{secom2025}, and A-MEM~\cite{amem2025} rely on faithful rewriting or compression, whereas graph and agentic pipelines such as HippoRAG~2~\cite{hipporag22025}, Zep~\cite{rasmussen2025zep}, and SimpleMem~\cite{simplemem2026} depend on entity-graph extraction or multi-step retrieval planning.

\begin{figure*}[t]
  \centering
  \includegraphics[width=\textwidth]{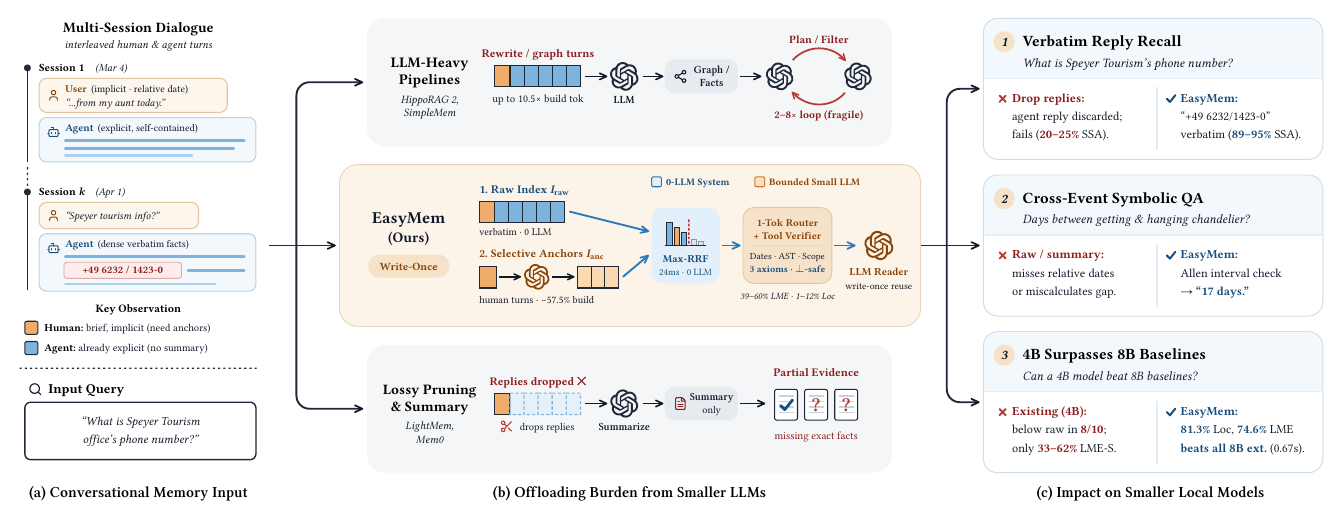}
  \caption{Offloading memory burden from smaller local LLMs. (a) Multi-session dialogues pair brief, implicit human turns with explicit, detailed agent replies. (b) Existing pipelines overload smaller local models with full-turn rewriting and multi-step planning loops or discard verbatim facts via lossy summarization. \sysname{} shifts lossless storage, dual-view retrieval, and formal verification to deterministic zero-LLM modules while confining the local model to bounded anchoring, one-token routing, conditional schema extraction, and single-pass reading. (c) Three representative contrasts showing verbatim assistant recall, verified cross-event intervals, and 4B accuracy surpassing every evaluated 8B external baseline.}
  \Description{Three-panel overview diagram contrasting conversational memory paradigms for smaller local models. Panel a shows a multi-session dialogue stream pairing short implicit human turns with detailed explicit agent replies. Panel b compares LLM-heavy rewriting and planning pipelines, EasyMem separating zero-LLM system modules from bounded small-LLM steps, and lossy pruning and summary stores. Panel c shows three contrast cards highlighting verbatim recall, verified cross-event intervals, and 4B performance surpassing all 8B external baselines.}
  \label{fig:teaser}
\end{figure*}

Privacy, latency, and cost motivate running memory agents on one smaller local open-weight model for both construction and QA~\cite{slmlightmem2026,cast2026}.
Under this end-to-end constraint, heavy generative pipelines suffer a sharp capability mismatch: across ten settings spanning three open-weight families, five published memory systems trail raw-turn hybrid retrieval in \textbf{39 of 50 comparisons}, including \textbf{all 20 on LongMemEval-S}.
Within Qwen3 on LoCoMo, regressions below raw retrieval rise from 2/5 at 8B--14B to 3/5 at 4B and \textbf{5/5 at 1.7B}; across the three 1.7B--4B Qwen3 settings, \textbf{13 of 15 comparisons} regress, with every baseline trailing at least twice.

Two structural bottlenecks drive this degradation (Figure~\ref{fig:teaser}).
Offline, retention is tied to generative fidelity: pruning assistant turns erases verbatim facts, while rewriting every turn degrades details on compact models even though assistant prose is self-contained.
Online, multi-step planners invoke 2--8 serial calls that widen error-propagation surfaces, while single-pass readers misresolve dates, speakers, and arithmetic from prose.
In our Section~\ref{sec:ablations} audit of Phase~III-off \sysname{} on 470 answerable LongMemEval-S queries, \textbf{79.1\% of remaining errors on 8B and 82.0\% on 4B} still occur at 91.1--92.1\% coverage; Phase~III holds coverage fixed while lifting accuracy by +3.6~pp at 4B and +5.8~pp at 8B.

\begin{figure*}[t]
  \centering
  \includegraphics[width=0.98\textwidth]{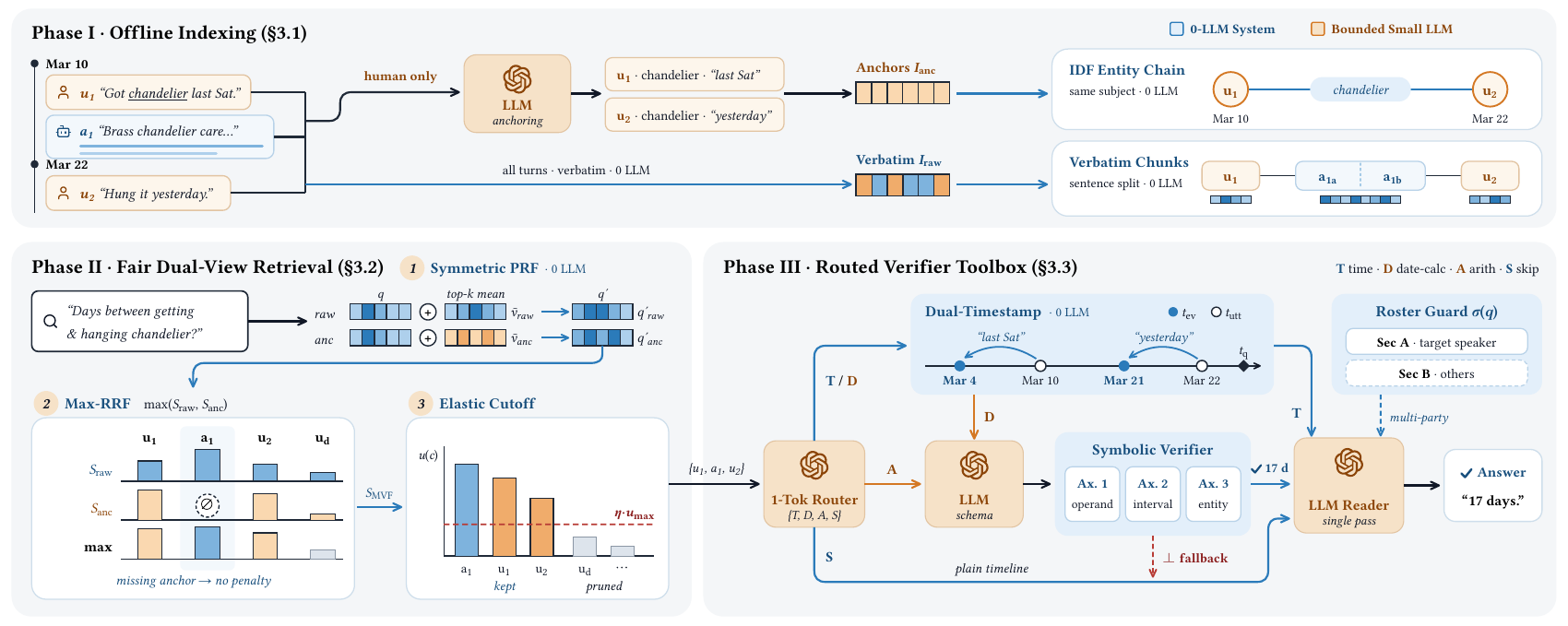}
  \caption{End-to-end architecture and responsibility division of \sysname{} across three phases. Blue denotes deterministic zero-LLM system modules and amber denotes bounded local small-LLM steps. \emph{Phase~I} (§\ref{sec:method_index}) stores all turns verbatim in $\iraw$ and limits one builder to human-turn anchors and same-subject IDF chains in $\ianc$. \emph{Phase~II} (§\ref{sec:method_ret}) runs zero-LLM dual-view retrieval with symmetric Rocchio PRF, missing-view-fair max-RRF, and excess-SNR stopping. \emph{Phase~III} (§\ref{sec:method_compile}) routes queries via one-token policy \{\texttt{T}: time-align, \texttt{D}: date-calc, \texttt{A}: arithmetic, \texttt{S}: skip\} plus zero-LLM roster guard $\sigma(q)$ to dispatch alignment, scoping, and three-axiom verification on demand.}
  \Description{Three-panel horizontal architecture diagram of EasyMem color-coded by responsibility division between deterministic zero-LLM system modules in blue and bounded local small-LLM steps in amber. Panel 1 shows Offline Indexing storing all turns verbatim into I_raw and only human turns into structured anchors and IDF entity chains in I_anc. Panel 2 shows Fair Dual-View Retrieval with symmetric PRF, an aligned Max-RRF matrix preserving assistant turns with empty anchor slots, and excess-SNR elastic stopping. Panel 3 shows the Routed Verifier Toolbox where a one-token router over D, A, T, and S plus a zero-LLM roster guard dispatches dual-timestamp alignment, multi-party scoping, and a three-axiom symbolic verifier with forward fallback to a single-pass LLM reader.}
  \label{fig:arch}
\end{figure*}

Effective long-term memory for smaller local models depends on where neural capacity is spent.
This raises our central question: how should memory responsibilities be divided between smaller language models and deterministic retrieval systems so compact models can build and use long-term memory without a larger model?
We present \textbf{\sysname{}}, confining the local model to bounded semantic tasks while shifting verbatim storage, retrieval control, and verifiable execution to zero-LLM modules across three linked phases (Figure~\ref{fig:arch}).
Offline (Section~\ref{sec:method_index}), storing all turns verbatim in $\iraw$ while anchoring only human turns in $\ianc$ avoids assistant-rewrite overhead, creating asymmetric views where assistant replies lack anchors.
Online (Section~\ref{sec:method_ret}), this asymmetry breaks additive rank merging, motivating axiomatic missing-view-fair max-RRF with zero-LLM feedback and elastic stopping.
Finally (Section~\ref{sec:method_compile}), because complete evidence alone leaves temporal, speaker, and numeric errors on compact readers, a one-token router and orthogonal zero-LLM participant guard invoke deterministic alignment, scoping, and $\bot$-safe symbolic verification strictly on demand.

Our contributions are threefold:
\begin{itemize}
  \setlength{\itemsep}{0.5pt}\setlength{\topsep}{1.5pt}
  \item \textbf{End-to-End Small-Model Failure Diagnosis:} Across ten open-weight settings, five memory baselines trail raw retrieval in 39/50 pairs, including 20/20 on LongMemEval-S and 13/15 on 1.7B--4B Qwen3, with $>$79\% of remaining answerable errors persisting at $>$91\% coverage (Sections~\ref{sec:exp},~\ref{sec:ablations}).
  \item \textbf{Responsibility Division and Axiomatic Verification:} We decouple verbatim $\iraw$ from human-only $\ianc$, cutting 8B LME-S build tokens by 57.5\% over all-turn anchoring, derive missing-view-fair max-RRF from three axioms with zero retrieval LLM calls, and pair one-token routing with a zero-LLM participant guard and $\bot$-safe verifier (Section~\ref{sec:method}).
  \item \textbf{Cross-Scale Gains and Capacity Allocation:} Across ten open-weight settings, \sysname{} beats raw retrieval by 2.2--13.2~pp, reaching up to 84.6\% on LoCoMo and 81.8\% on LongMemEval-S while \texttt{Qwen3-4B} beats all 8B external baselines. Seven-reader reuse and $2\times 2\times 2$ decoupling show extra capacity pays off most on the active front-end (Sections~\ref{sec:exp}--\ref{sec:analysis}).
\end{itemize}

\section{Related Work}
\label{sec:related}

\paragraph{Summary Memory and Small-Model Deployment}
Agent memories evolved from memory streams, paging, and gist compression~\cite{generativeagents2023,memorybank2024,memgpt2023,readagent2024,memoryos2025,premem2025} to LLM-driven fact mutation in Mem0~\cite{mem02025} and iterative Zettelkasten linking in A-MEM~\cite{amem2025}.
To curb token cost, SeCom~\cite{secom2025} pairs topical segmentation with compression~\cite{llmlingua22024,longllmlingua2024,recomp2024}, and ICLR~2026 LightMem~\cite{lightmem2025} (our Tables~\ref{tab:overall_main}--\ref{tab:cat_main} baseline) pre-compresses tokens while indexing only user turns via its official LongMemEval \texttt{user\_only} setting.
Controlled audits show explicit memory construction loses answer-relevant details and often trails raw-history retrieval~\cite{zhou2026reprolightmem,zhou2026explicit}; specifically, Zhou et al.~\cite{zhou2026explicit} observe explicit-memory gains for a 1.7B reader under tight budgets when memories are built by a 30B model (\texttt{Qwen3-30B-A3B}).
Other small-model designs also split scales: ACL~2026 LightMem~\cite{slmlightmem2026} pairs 1B--3B online modules with a long-context offline consolidator, while CAST~\cite{cast2026} fixes GPT-4o as the QA reader.
In contrast, \sysname{} studies the single-model end-to-end regime where one compact model builds and uses memory without any larger helper.

\paragraph{Graph and Multi-Step Agentic Memory}
Another line builds recursive trees, trajectory forests, or graphs~\cite{raptor2024,ke2026dmf,hipporag2024,structmem2026,chainmemory2026,mnemis2026}: HippoRAG~2~\cite{hipporag22025} pairs OpenIE graphs with Personalized PageRank and online triple filtering, Zep~\cite{rasmussen2025zep} and APEX-MEM~\cite{apexmem2026} track temporal graphs, and agentic systems adopt boundary-guided retrieval~\cite{hingemem2026} or multi-round online planning~\cite{simplemem2026}, including small-model runs.
Instead of multi-step LLM retrieval planning, \sysname{} links cross-session updates deterministically via subject-entity chains and invests selective online compute solely in verifiable compilation.

\paragraph{Conversational IR, Denoising, and Symbolic Verification}
Conversational RAG increasingly treats context assembly as denoising~\cite{dpr2020,rag2020,dai2026denoising,selfrag2024,robustrag2024,astuterag2025,factualdecomp2025}, removing online rewriting via sparse distillation~\cite{lupart2025disco}, personalizing first-stage retrieval~\cite{shi2025cfrag}, and adapting cutoff depth beyond fixed top-$k$~\cite{ma2022lecut,meng2024rlt,setr2025}.
LongMemEval~\cite{longmemeval2024} Appendix~E.3 reported that key merging lifted LongMemEval-M round-level Recall@10 from 0.692 to 0.784, whereas rank merging fell to 0.568, which the authors attributed to index expansion; under role-asymmetric indexing, we identify an additional single-view ranking penalty and resolve it via Eq.~\eqref{eq:mvf}.
Closest concurrent works preserve raw-log access with multi-view reranking in Threader~\cite{threader2026}, separate retrieval from query-conditioned compilation in MemCompile~\cite{memcompile2026}, or build cue-linked graphs~\cite{cuemem2026}, while PAL~\cite{pal2023} delegates math to unconstrained code generation.
\sysname{} combines axiomatic single-view-fair fusion over decoupled $\iraw$ and $\ianc$ with a routed verifier checking Allen partial-date intervals~\cite{allen1983intervals} and verbatim operands with $\bot$-safe abstention.

\section{Methodology}
\label{sec:method}

\paragraph{Overview and Problem Formulation}
\sysname{} shifts lossless storage, retrieval control, and formal calculation to deterministic modules while confining the local small LLM to bounded semantic tasks (Figure~\ref{fig:arch}).
Formally, an agent maintains a chronological multi-session history $\mathcal{H} = \{S_1, \dots, S_M\}$ where session $S_m$ carries timestamp $t_m$ and turns $u = (\mathrm{id}, r, s, x, t_m)$ record ID, role $r \in \{\mathrm{human}, \mathrm{assistant}\}$, speaker $s$, and verbatim text $x$.
Given query $q$ at time $t_q$, \sysname{} builds one persistent offline store $\mathcal{M}(\mathcal{H})$ once and compiles a fresh grounded context $\mathcal{C}(q)$ per query for single-pass local QA.

\subsection{Lossless Verbatim Indexing and Role-Selective Anchoring (Offline)}
\label{sec:method_index}

\paragraph{Verbatim Raw Index $\iraw$}
Every turn in $\mathcal{H}$ is stored verbatim without summarization or pruning; turns exceeding the encoder window split on sentence boundaries into chunks $c \in \iraw$ inheriting parent ID, speaker $s_c$, role $r_c$, and timestamp $t_c$.
Each chunk is indexed in FP16 \texttt{BAAI/bge-m3}~\cite{chen2024m3embedding} and BM25~\cite{bm252009} over ``$s_c\; x_c$'', preserving exact numbers, names, and assistant replies.

\paragraph{Role-Selective Human Anchors $\ianc$}
To resolve brief, coreference-dependent utterances without rewriting explicit assistant prose, \sysname{} invokes the builder LLM strictly on non-assistant turns where $r \neq \mathrm{assistant}$.
On two-party human LoCoMo dialogues, both speakers are human so neither side is skipped; on single-user LongMemEval-S, skipping assistant turns cuts build tokens by 57.5\% (Table~\ref{tab:controls}B).
Human turns are batched with a 35-word hint from any preceding assistant reply to resolve pronouns without storing rewritten assistant prose (Section~\ref{sec:setup}).
For each memorable human turn chosen by the builder, it emits seven-key anchor cards in Eq.~\eqref{eq:anchor}:
\begin{equation}
  a = \big(t,\; \mathrm{subj},\; \mathrm{ents},\; \mathrm{topic},\; \mathrm{kind},\; \mathrm{fact},\; \mathrm{rel\_time}\big),
  \label{eq:anchor}
\end{equation}
mapping turn index $t$, speaker $\mathrm{subj}$, entities $\mathrm{ents}$, $\mathrm{topic}$, $\mathrm{kind} \in \{\mathrm{fact}, \mathrm{event}, \allowbreak \mathrm{preference}, \mathrm{plan}, \mathrm{update}\}$, self-contained $\mathrm{fact}$, and verbatim $\mathrm{rel\_time}$ (empty if absent) with zero calendar math.
Strict JSON parsing strips fences and recovers truncated objects; parsing guarantees schema structure rather than factual truth, so verbatim $\iraw$ remains authoritative on any conflict.

\paragraph{Deterministic IDF Entity Chains}
Without graph-building LLM calls, \sysname{} links anchors sharing a normalized pair $(\mathrm{subj}, e)$ into bounded-length chains weighted by $\mathrm{idf}(e) = \log\frac{|\ianc|+1}{\mathrm{df}(e)+1}$, pruning singletons and generic entities (Section~\ref{sec:setup}).

\subsection{Axiomatic Missing-View-Fair Retrieval and Elastic Stopping (Online)}
\label{sec:method_ret}

\paragraph{Dual-View Hybrid Retrieval and Symmetric PRF}
Online retrieval runs zero LLM calls, encoding $q$ once with \texttt{bge-m3} plus a speaker-stripped query $q_{\setminus P}$ when a multi-party query names one speaker $P$; empty $\ianc$ falls back cleanly to $\iraw$.
Four RRF channels~\cite{rrf2009} score rank-$r$ candidates by $(k+r)^{-1}$, or zero if absent, over raw dense $\ell_{\mathrm{rd}}$, raw positive BM25 $\ell_{\mathrm{rb}}$, anchor dense $\ell_{\mathrm{ad}}$, and anchor positive BM25 $\ell_{\mathrm{ab}}$.
Each anchor projects onto its parent turn's best raw-dense chunk $c^*(a) = \arg\max_{c \in \mathrm{turn}(a)} \cos(q, c)$ via max-pooling across same-turn cards to form $\ell_{\mathrm{ad}}^{(c)}$ and $\ell_{\mathrm{ab}}^{(c)}$.
Symmetric Rocchio PRF~\cite{rocchio1971} in Eq.~\eqref{eq:prf} expands both spaces over top raw chunks $\mathcal{T}_{\mathrm{raw}}$ and anchors $\mathcal{T}_{\mathrm{anc}}$, prioritizing speaker $P$ when named, to produce $\ell_{\mathrm{rprf}}$ and $\ell_{\mathrm{aprf}}^{(c)}$:
\begin{equation}
  q'_{\mathrm{raw}} = \mathrm{norm}\!\left(\tfrac{1}{2}q + \tfrac{1}{2}\bar{\mathbf{v}}_{\mathcal{T}_{\mathrm{raw}}}\right), \quad
  q'_{\mathrm{anc}} = \mathrm{norm}\!\left(\tfrac{1}{2}q + \tfrac{1}{2}\bar{\mathbf{v}}_{\mathcal{T}_{\mathrm{anc}}}\right).
  \label{eq:prf}
\end{equation}

\paragraph{Axiomatic Missing-View-Fair Max-RRF}
Additive fusion penalizes assistant turns because they carry zero anchors ($\ell_{\mathrm{ad}}^{(c)} = \ell_{\mathrm{ab}}^{(c)} = \ell_{\mathrm{aprf}}^{(c)} = 0$), capping their maximum attainable score at half that of dual-view turns.
Let $x = S_{\mathrm{raw}}(c) = \ell_{\mathrm{rd}}(c) + \ell_{\mathrm{rb}}(c) + \ell_{\mathrm{rprf}}(c) \ge 0$ and $y = S_{\mathrm{anc}}(c) = \ell_{\mathrm{ad}}^{(c)}(c) + \ell_{\mathrm{ab}}^{(c)}(c) + \ell_{\mathrm{aprf}}^{(c)}(c) \ge 0$.
We require a coordinatewise nondecreasing operator $F(x,y)$ satisfying \emph{missing-view invariance}, $F(x,0) = F(0,x) = x$, and \emph{idempotence}, $F(x,x) = x$, preventing double-counting of the same turn.
For $x \ge y \ge 0$, monotonicity implies $x = F(x,0) \le F(x,y) \le F(x,x) = x$; for $y > x$, $y = F(0,y) \le F(x,y) \le F(y,y) = y$.
These axioms uniquely yield Eq.~\eqref{eq:mvf} without fusion weights beyond RRF's $k$:
\begin{equation}
  \smvf(c) = \max\big(S_{\mathrm{raw}}(c),\; S_{\mathrm{anc}}(c)\big).
  \label{eq:mvf}
\end{equation}
By contrast, \texttt{Sum-RRF} breaks idempotence via $F(x,x)=2x$, while \texttt{Available-View Mean} breaks monotonicity at $y=0$ via $F(x,\epsilon)=(x+\epsilon)/2 < x = F(x,0)$ for $0 < \epsilon < x$.
This guarantee governs fused scores rather than equalizing per-role recall; Table~\ref{tab:controls}A confirms \texttt{Sum}'s assistant-recall drop and \texttt{Mean}'s lower user and All-Gold recall.

\paragraph{Length-Normalized Excess-SNR Elastic Stopping}
Fixed top-$k$ lists inject trailing noise on simple lookups while truncating multi-session evidence~\cite{ma2022lecut,meng2024rlt,setr2025,dai2026denoising}.
Treating per-history medians $m_{\mathrm{raw}}, m_{\mathrm{anc}}$ as the noise floor, we measure signal as pre-PRF excess cosine similarity above the median in Eq.~\eqref{eq:excess}:
\begin{equation}
\begin{aligned}
  e(c) = \max\Big(&\big[\cos(q_{\mathrm{sig}}, c) - m_{\mathrm{raw}}\big]_+, \\
                  &\max_{a \in \mathrm{turn}(c)} \big[\cos(q_{\mathrm{sig}}, a) - m_{\mathrm{anc}}\big]_+\Big),
\end{aligned}
  \label{eq:excess}
\end{equation}
where $[z]_+ = \max(0, z)$, the anchor term defaults to zero when $\mathrm{turn}(c)$ has no anchors, and $q_{\mathrm{sig}} = q_{\setminus P}$ for single-speaker multi-party queries or $q$ otherwise.
A square-root length utility in Eq.~\eqref{eq:util} prevents long replies from crowding out brief facts:
\begin{equation}
  u(c) = \frac{\smvf(c)\cdot e(c)}{\sqrt{\max(\ell_c, 64)/64}},
  \label{eq:util}
\end{equation}
with chunk token length $\ell_c$, retaining chunks satisfying $u(c) \ge \eta\, u_{\max}$ at $\eta=0.25$ and falling back to top $k_{\min}=2$ under $\smvf$ when fewer than two pass.
Timeline anchors apply $u_a(a) = S_{\mathrm{anc}}(a)e_{\mathrm{anc}}(a) \ge \eta\, u_{a,\max}$ above a cosine floor, expanded with high-IDF same-chain siblings (Section~\ref{sec:setup}).

\subsection{Routed Verifier Toolbox}
\label{sec:method_compile}

Even at high coverage, smaller readers misresolve relative dates, conflate speakers, or miscalculate intervals and sums (Section~\ref{sec:ablations}).
Phase~III unifies context grounding and formal calculation over a chronological plain timeline pairing pointers to anchor notes \texttt{[N\#]} and verbatim excerpts \texttt{[E\#]}.
Eq.~\eqref{eq:router} activates only the deterministic tools needed for $q$:
\begin{equation}
  \tau_q = \mathrm{Route}_\theta(q) \in \{\texttt{D},\; \texttt{A},\; \texttt{T},\; \texttt{S}\}, \qquad
  \sigma_q = \sigma\big(q, \mathcal{S}(\mathcal{H})\big) \in \{\texttt{P},\; \varnothing\},
  \label{eq:router}
\end{equation}
where $\mathrm{Route}_\theta$ reuses the active front-end backbone, matched to the reader in self-built runs and frozen in Table~\ref{tab:reuse}, running one zero-temperature, query-only token pass with zero extra models or regexes and defaulting to \texttt{S} on invalid output, while $\sigma$ is a zero-LLM roster guard over $\mathcal{S}(\mathcal{H})$.

\begin{table*}[t]
  \centering
  \caption{Full \textbf{LoCoMo} accuracy (\%) and dual-stage token cost across six open-weight backbones arranged two per row (1,986 Qs; \texttt{max\_tokens=256}, \texttt{gpt-4o-mini-2024-07-18} judge). \emph{All}: 1,986 Qs; \emph{C1--4}: 1,540 answerable Qs; \emph{Temp}: 321 temporal Qs; \emph{Adv}: 446 adversarial refusals; \emph{Bld}: offline build tokens (M/history across 10 histories; --: zero generative build); \emph{In/Q}: total online input tokens/Q. \textbf{Bold}: column best (ties shared); \dashuline{dashed}: 2nd; $\dagger$: same-backbone \sysname{} wins at Holm $p_{\mathrm{Holm}} \le 2.69\times 10^{-7}$ (42/42 pairs).}
  \label{tab:overall_main}
  \fontsize{8.0pt}{8.4pt}\selectfont
  \setlength{\tabcolsep}{8.6pt}
  \renewcommand{\arraystretch}{0.92}
  \begin{tabular}{@{}l | w{r}{2.30em}@{\hspace{21.0pt}} w{r}{2.30em} w{r}{2.15em} w{r}{1.85em} w{r}{1.80em} w{r}{2.75em} | w{r}{2.30em}@{\hspace{21.0pt}} w{r}{2.30em} w{r}{2.15em} w{r}{1.85em} w{r}{1.80em} w{r}{2.75em}@{}}
    \toprule
    \textbf{Method} & \textbf{All} & \textbf{C1--4} & \textbf{Temp} & \textbf{Adv} & \textbf{Bld} & \textbf{In/Q} & \textbf{All} & \textbf{C1--4} & \textbf{Temp} & \textbf{Adv} & \textbf{Bld} & \textbf{In/Q} \\
    \midrule
    \multicolumn{1}{@{}l|}{\cellcolor{hdrtint}\textit{Backbone}} & \multicolumn{6}{c|}{\cellcolor{hdrtint}\textit{Qwen3-1.7B (Alibaba, 1.7B)}} & \multicolumn{6}{c@{}}{\cellcolor{hdrtint}\textit{Qwen3-4B (Alibaba, 4B)}} \\
    Raw hybrid & 59.16\sig & 72.08 & 44.2 & 14.6 & \na[1.65em] & 1,676 & 70.04\sig & 76.56 & 51.4 & 47.5 & \na[1.65em] & 1,676 \\
    +BGE reranker & \dashuline{61.63}\sig & \dashuline{76.04} & \dashuline{51.1} & 11.9 & \na[1.65em] & \dashuline{1,510} & 71.40\sig & 77.92 & 50.8 & 48.9 & \na[1.65em] & 1,510 \\
    Mem0 & 29.31\sig & 20.39 & 7.5 & \textbf{60.1} & 2.29 & \textbf{783} & 50.50\sig & 49.09 & 24.3 & 55.4 & 2.57 & \textbf{1,068} \\
    LightMem & 55.24\sig & 64.35 & 35.2 & 23.8 & 1.38 & 3,141 & 68.33\sig & 75.19 & 52.3 & 44.6 & 1.26 & 3,450 \\
    SeCom & 55.59\sig & 67.21 & 41.4 & 15.5 & \textbf{0.46} & 2,016 & 68.08\sig & 72.08 & 50.5 & 54.3 & \textbf{0.52} & 1,832 \\
    HippoRAG 2 & 58.26\sig & 71.62 & 44.5 & 12.1 & 1.19 & 5,870 & \dashuline{73.56}\sig & \dashuline{79.16} & \dashuline{58.6} & 54.3 & 1.26 & 5,758 \\
    SimpleMem & 39.38\sig & 38.64 & 13.4 & \dashuline{41.9} & 3.68 & 13,581 & 72.05\sig & 76.23 & 51.1 & \dashuline{57.6} & 1.05 & 10,276 \\
    \rowcolor{emtint} \textbf{\sysname{} (Ours)} & \textbf{66.92} & \textbf{79.22} & \textbf{61.1} & 24.4 & \dashuline{0.74} & 1,517 & \textbf{81.32} & \textbf{83.31} & \textbf{74.5} & \textbf{74.4} & \dashuline{0.64} & \dashuline{1,504} \\
    \midrule
    \multicolumn{1}{@{}l|}{\cellcolor{hdrtint}\textit{Backbone}} & \multicolumn{6}{c|}{\cellcolor{hdrtint}\textit{Qwen3-8B (Alibaba, 8B)}} & \multicolumn{6}{c@{}}{\cellcolor{hdrtint}\textit{Qwen3-14B (Alibaba, 14B)}} \\
    Raw hybrid & 72.16\sig & 76.95 & 54.5 & 55.6 & \na[1.65em] & 1,676 & 74.17\sig & 77.40 & 59.8 & 63.0 & \na[1.65em] & 1,676 \\
    +BGE reranker & 73.72\sig & \dashuline{78.31} & 54.5 & 57.8 & \na[1.65em] & \dashuline{1,510} & 76.59\sig & \dashuline{80.26} & 62.3 & 63.9 & \na[1.65em] & \dashuline{1,510} \\
    Mem0 & 54.68\sig & 48.77 & 31.2 & \dashuline{75.1} & 2.65 & \textbf{1,074} & 56.65\sig & 51.43 & 33.0 & \dashuline{74.7} & 2.73 & \textbf{1,105} \\
    LightMem & 73.67\sig & 77.27 & \dashuline{61.7} & 61.2 & 1.34 & 3,137 & 76.44\sig & 78.31 & \dashuline{67.0} & 70.0 & 1.26 & 3,251 \\
    SeCom & 69.89\sig & 71.88 & 52.3 & 63.0 & \textbf{0.47} & 1,688 & 72.46\sig & 73.05 & 56.1 & 70.4 & \textbf{0.52} & 1,690 \\
    HippoRAG 2 & 72.86\sig & 77.60 & 53.3 & 56.5 & 1.14 & 5,761 & \dashuline{77.84}\sig & 80.00 & 63.9 & 70.4 & 1.08 & 5,740 \\
    SimpleMem & \dashuline{73.87}\sig & 76.49 & 49.2 & 64.8 & 1.35 & 20,697 & 75.93\sig & 78.31 & 56.4 & 67.7 & 1.20 & 13,008 \\
    \rowcolor{emtint} \textbf{\sysname{} (Ours)} & \textbf{83.59} & \textbf{83.96} & \textbf{76.3} & \textbf{82.3} & \dashuline{0.61} & 1,537 & \textbf{84.59} & \textbf{85.26} & \textbf{81.9} & \textbf{82.3} & \dashuline{0.62} & 1,597 \\
    \midrule
    \multicolumn{1}{@{}l|}{\cellcolor{hdrtint}\textit{Backbone}} & \multicolumn{6}{c|}{\cellcolor{hdrtint}\textit{Llama-3.1-8B (Meta, 8B)}} & \multicolumn{6}{c@{}}{\cellcolor{hdrtint}\textit{Gemma-3-12B-IT (Google, 12B)}} \\
    Raw hybrid & 76.23\sig & 77.47 & \dashuline{64.5} & 72.0 & \na[1.65em] & 1,612 & 70.69\sig & 77.14 & 52.3 & 48.4 & \na[1.65em] & 1,740 \\
    +BGE reranker & \dashuline{79.25}\sig & \dashuline{80.06} & 63.2 & 76.5 & \na[1.65em] & \dashuline{1,460} & 73.56\sig & 79.68 & 56.1 & 52.5 & \na[1.65em] & 1,559 \\
    Mem0 & 42.65\sig & 33.12 & 16.5 & 75.6 & 2.38 & \textbf{913} & 53.93\sig & 58.57 & 37.7 & 37.9 & 2.90 & \textbf{986} \\
    LightMem & 73.92\sig & 71.30 & 55.1 & 83.0 & 2.27 & 2,362 & 69.64\sig & 74.22 & 51.4 & 53.8 & 1.36 & 3,186 \\
    SeCom & 74.47\sig & 72.92 & 57.3 & 79.8 & \textbf{0.59} & 1,603 & 69.54\sig & 72.40 & 53.9 & \dashuline{59.6} & \textbf{0.57} & \dashuline{1,512} \\
    HippoRAG 2 & 76.44\sig & 78.51 & 62.6 & 69.3 & 1.21 & 5,644 & 73.11\sig & \dashuline{79.87} & \dashuline{62.0} & 49.8 & 1.07 & 5,937 \\
    SimpleMem & 64.35\sig & 56.75 & 35.5 & \dashuline{90.6} & 1.10 & 11,785 & \dashuline{74.32}\sig & 78.77 & 55.8 & 59.0 & 1.34 & 12,505 \\
    \rowcolor{emtint} \textbf{\sysname{} (Ours)} & \textbf{84.59} & \textbf{82.47} & \textbf{79.1} & \textbf{91.9} & \dashuline{0.69} & 1,649 & \textbf{83.69} & \textbf{85.45} & \textbf{81.9} & \textbf{77.6} & \dashuline{0.71} & 1,559 \\
    \bottomrule
  \end{tabular}
\end{table*}

\paragraph{Fast Path and Demand-Routed Grounding}
Class \texttt{S} passes the plain chronological timeline straight to the reader; together, classes \texttt{S} and \texttt{T} skip symbolic compilation on 87.8--99.1\% of LoCoMo and 40.0--60.6\% of LongMemEval-S queries independently of $\sigma_q$.
Overwriting utterance dates breaks remark-time queries, whereas omitting resolution burdens compact readers~\cite{timedial2021,tiser2025}.
When $\tau_q \in \{\texttt{T}, \texttt{D}\}$, a deterministic aligner annotates each entry with utterance date $t_{\mathrm{utt}}$, offset to $t_q$, prior gap $+\Delta$, and \texttt{[event: $t_{\mathrm{ev}}$ | offset]} whenever a relative cue resolves against $t_{\mathrm{utt}}$ to $t_{\mathrm{ev}} \neq t_{\mathrm{utt}}$; class \texttt{T} exits straight to the reader.
Orthogonally, when $|\mathcal{S}(\mathcal{H})| \ge 2$ and $q$ names one participant $P$, $\sigma_q = \texttt{P}$ splits records into \textbf{Section~A} for $P$ and \textbf{Section~B} for others, prepending an attribution notice if Section~A is empty, query terms appear only in Section~B, or a non-$P$ anchor dominates under $q_{\setminus P}$ (Section~\ref{sec:setup}).
On single-user logs, $\sigma_q = \varnothing$ stays inactive across all 500 queries.

\paragraph{Symbolic Date and Arithmetic Calculators}
Only multi-point date-interval or ordering queries under \texttt{D} and verbatim numeric queries under \texttt{A} invoke one bounded zero-temperature JSON schema pass; a structural guard skips compilation when fewer than two turns are retrieved or an attribution notice is active.
Reusing Phase~I's \textbf{role-asymmetry principle}, whenever at least two non-assistant entries exist the compiler omits verbose assistant \texttt{[E\#]} prose from its own prompt while preserving verbatim replies for the reader, cutting compiler prompt tokens by 34.2\% on \texttt{Qwen3-8B} in Table~\ref{tab:controls}C after excluding 177 shared router tokens/Q.
A deterministic verifier then audits and executes the schema under three axioms:
\begin{enumerate}
  \setlength{\itemsep}{0.5pt}\setlength{\topsep}{1.5pt}
  \item \textbf{Axiom~1: Pointer and Operand Grounding.} Every pointer $p \in \{\texttt{[N\#]}, \texttt{[E\#]}\}$ must exist in context, and every numeric operand in a safe AST over $\{+,-,\times,\div\}$ must appear verbatim in that cited entry.
  \item \textbf{Axiom~2: Allen Partial-Date Intervals.} Each cited ISO date maps to a closed Gregorian interval $[d_{\mathrm{lo}}, d_{\mathrm{hi}}]$~\cite{allen1983intervals}; \texttt{interval\_between} requires day-precise endpoints without conflicting stated durations in event labels, while \texttt{order\_events} requires non-overlapping intervals $d_{\mathrm{hi}}^{(i)} < d_{\mathrm{lo}}^{(i+1)}$ with calendar projection from $t_q$.
  \item \textbf{Axiom~3: Query-Entity and Unit Soundness.} Every mid-sentence named entity in $q$ outside calendar constants and every non-standard arithmetic unit must appear in context.
\end{enumerate}
If any JSON, pointer, operand, date-precision, or entity-unit check fails, the verifier emits $\bot$, withdraws the unverified table, and falls back to the aligned timeline while retaining deterministic query-window calendar hints on \texttt{D} queries, accounting for 7 applied items on 4B and 4 on 8B in Table~\ref{tab:controls}D.
These deterministic checks reject ungrounded inputs, though they cannot guarantee that the model selected the semantically relevant events.

\section{Experimental Setup and Main Results}
\label{sec:exp}

We ask five research questions.
First, we test whether existing memory systems trail raw retrieval on smaller models and whether \sysname{} closes this gap (\textbf{RQ1}), and identify which question types drive the gains (\textbf{RQ2}).
Next, we test how one frozen 4B front-end transfers and where scaling front-end versus reader capacity pays off (\textbf{RQ3}), determine which post-retrieval errors persist at high coverage and which deterministic tools remove them (\textbf{RQ4}), and benchmark token reallocation and serial latency against baselines (\textbf{RQ5}).

\subsection{Experimental Setup}
\label{sec:setup}

\paragraph{Benchmarks}
We evaluate 100\% of two official benchmarks without subsampling.
\textbf{LoCoMo}~\cite{maharana-etal-2024-evaluating} has 1,986 questions across 10 multi-party human histories spanning 5,882 turns, including 1,540 Category~1--4 answerable items and 446 Category~5 adversarial refusals.
\textbf{LongMemEval-S}~\cite{longmemeval2024} has 500 questions across 500 single-user assistant histories averaging 127.7k tokens/history over 246,750 total turns, with 30 overlapping abstentions.

\paragraph{Symmetric Baselines and Backbones}
We test seven external baselines: two zero-build retrieval baselines under fixed 1.5k--2.0k verbatim budgets, \textbf{Raw hybrid} using \texttt{bge-m3} plus BM25 RRF and \textbf{+BGE} adding \texttt{BAAI/bge-reranker-v2-m3}, plus five memory systems preserving official build and retrieval logic with released defaults: \textbf{Mem0} v1.0.5~\cite{mem02025}, ICLR~2026 \textbf{LightMem}~\cite{lightmem2025} using its official \texttt{user\_only} LongMemEval configuration, \textbf{SeCom}~\cite{secom2025}, \textbf{HippoRAG~2}~\cite{hipporag22025}, and \textbf{SimpleMem}~\cite{simplemem2026}.
All systems share FP16 \texttt{bge-m3}, one reader prompt, matched builder-equals-reader backbones via vLLM~\cite{vllm2023} with Qwen3 non-thinking mode, reader \texttt{temperature=0.1}, \texttt{top\_p=1.0}, \texttt{seed=42}, and output caps of 256 on LoCoMo and 512 on LongMemEval-S.
Tables~\ref{tab:overall_main}--\ref{tab:cat_main} cover six open-weight backbones: Alibaba \texttt{Qwen3-1.7B/4B/8B/14B}~\cite{qwen32025}, Meta \texttt{Llama-3.1-8B-Instruct}~\cite{grattafiori2024llama3}, and Google \texttt{Gemma-3-12B-IT}~\cite{gemma32025}, with a proxy merging adjacent same-role turns for Gemma.

\begin{table*}[t]
  \centering
  \caption{Full \textbf{LongMemEval-S} accuracy (\%) and dual-stage token cost across four open-weight backbones arranged two per row (500 Qs, 128k tokens/history; \texttt{max\_tokens=512}, \texttt{gpt-4o-mini-2024-07-18} judge). \emph{All}: 500 Qs; slices: assistant-origin \emph{SSA} (56), temporal \emph{TR} (133), and multi-session \emph{MS} (133). \emph{Bld}: total offline build tokens (M across all 500 histories; --: zero generative build; HippoRAG~2$^*$ caches OpenIE); \emph{In/Q}: total online input tokens/Q; full calls/Q (excluding 1-token routing) are 1.00 (Raw/+BGE/Mem0/LightMem/SeCom), 1.39--1.60 (\sysname{}), 2.00 (HippoRAG~2), and 6.81--7.92 (SimpleMem). \textbf{Bold}: best (ties shared); \dashuline{dashed}: 2nd; $\dagger$: same-backbone $p_{\mathrm{Holm}} \le 2.71\times 10^{-2}$ (26 significant wins; 2 n.s.).}
  \label{tab:cat_main}
  \fontsize{8.0pt}{8.4pt}\selectfont
  \setlength{\tabcolsep}{8.5pt}
  \renewcommand{\arraystretch}{0.93}
  \begin{tabular}{@{}l | w{r}{2.30em}@{\hspace{20.8pt}} w{r}{1.85em} w{r}{1.85em} w{r}{1.85em} w{r}{2.80em} w{r}{2.75em} | w{r}{2.30em}@{\hspace{20.8pt}} w{r}{1.85em} w{r}{1.85em} w{r}{1.85em} w{r}{2.80em} w{r}{2.75em}@{}}
    \toprule
    \textbf{Method} & \textbf{All} & \textbf{SSA} & \textbf{TR} & \textbf{MS} & \textbf{Bld} & \textbf{In/Q} & \textbf{All} & \textbf{SSA} & \textbf{TR} & \textbf{MS} & \textbf{Bld} & \textbf{In/Q} \\
    \midrule
    \multicolumn{1}{@{}l|}{\cellcolor{hdrtint}\textit{Backbone}} & \multicolumn{6}{c|}{\cellcolor{hdrtint}\textit{Qwen3-4B (Alibaba, 4B)}} & \multicolumn{6}{c@{}}{\cellcolor{hdrtint}\textit{Qwen3-8B (Alibaba, 8B)}} \\
    Raw hybrid & \dashuline{65.60}\sig & \dashuline{91.1} & 46.6 & \dashuline{54.9} & \na[2.35em] & 1,937 & 64.20\sig & \textbf{96.4} & \dashuline{46.6} & 50.4 & \na[2.35em] & 1,937 \\
    +BGE reranker & 63.60\sig & 85.7 & \dashuline{48.9} & 51.1 & \na[2.35em] & 1,965 & \dashuline{65.20}\sig & \textbf{96.4} & 45.1 & 50.4 & \na[2.35em] & 1,965 \\
    Mem0 & 33.00\sig & 14.3 & 33.1 & 29.3 & 118.84 & \dashuline{1,215} & 44.80\sig & 21.4 & 39.1 & 41.4 & 114.42 & \dashuline{1,219} \\
    LightMem & 53.80\sig & 21.4 & 45.9 & 54.1 & \textbf{24.30} & \textbf{1,097} & 56.20\sig & 25.0 & 44.4 & \dashuline{57.1} & \textbf{24.71} & \textbf{1,149} \\
    SeCom & 51.60\sig & \textbf{92.9} & 33.1 & 39.1 & 74.74 & 7,879 & 53.60\sig & \textbf{96.4} & 36.1 & 42.9 & 77.60 & 6,237 \\
    HippoRAG 2$^*$ & 62.00\sig & \textbf{92.9} & 42.9 & 48.1 & 259.56 & 5,382 & 61.60\sig & \textbf{96.4} & 39.8 & 51.1 & 286.31 & 5,355 \\
    SimpleMem & 36.20\sig & 48.2 & 28.6 & 26.3 & 113.65 & 15,096 & 43.00\sig & 51.8 & 25.6 & 36.1 & 128.88 & 19,107 \\
    \rowcolor{emtint} \textbf{\sysname{} (Ours)} & \textbf{74.60} & \dashuline{91.1} & \textbf{63.9} & \textbf{66.9} & \dashuline{27.90} & 2,462 & \textbf{77.40} & \dashuline{94.6} & \textbf{71.4} & \textbf{68.4} & \dashuline{27.37} & 2,481 \\
    \midrule
    \multicolumn{1}{@{}l|}{\cellcolor{hdrtint}\textit{Backbone}} & \multicolumn{6}{c|}{\cellcolor{hdrtint}\textit{Llama-3.1-8B (Meta, 8B)}} & \multicolumn{6}{c@{}}{\cellcolor{hdrtint}\textit{Gemma-3-12B-IT (Google, 12B)}} \\
    Raw hybrid & 70.20 & 94.6 & 53.4 & 58.6 & \na[2.35em] & 1,913 & 70.00\sig & \dashuline{96.4} & 51.9 & 54.1 & \na[2.35em] & 1,962 \\
    +BGE reranker & \textbf{73.00} & \dashuline{96.4} & \dashuline{57.9} & \textbf{64.7} & \na[2.35em] & 1,943 & \dashuline{71.80}\sig & \textbf{98.2} & 51.9 & 57.1 & \na[2.35em] & 1,980 \\
    Mem0 & 22.40\sig & 1.8 & 23.3 & 16.5 & 100.71 & \dashuline{1,031} & 49.60\sig & 16.1 & 46.6 & 47.4 & 131.80 & \dashuline{1,185} \\
    LightMem & 56.80\sig & 19.6 & 46.6 & \dashuline{60.2} & \textbf{23.78} & \textbf{820} & 63.00\sig & 19.6 & \dashuline{59.4} & \dashuline{66.9} & \textbf{26.41} & \textbf{979} \\
    SeCom & 56.40\sig & 94.6 & 38.3 & 43.6 & 80.54 & 7,451 & 55.40\sig & \textbf{98.2} & 33.8 & 38.3 & 81.05 & 3,329 \\
    HippoRAG 2$^*$ & 66.00\sig & \textbf{98.2} & 49.6 & 53.4 & 299.81 & 5,175 & 64.60\sig & \dashuline{96.4} & 45.1 & 50.4 & 294.73 & 5,544 \\
    SimpleMem & 30.60\sig & 51.8 & 15.8 & 22.6 & 158.60 & 10,858 & 59.40\sig & 71.4 & 47.4 & 51.1 & 206.06 & 16,917 \\
    \rowcolor{emtint} \textbf{\sysname{} (Ours)} & \dashuline{72.40} & 89.3 & \textbf{63.2} & \dashuline{60.2} & \dashuline{29.13} & 2,510 & \textbf{81.80} & 92.9 & \textbf{77.4} & \textbf{69.9} & \dashuline{30.89} & 2,427 \\
    \bottomrule
  \end{tabular}
\end{table*}

\paragraph{Implementation Details}
All runs share fixed defaults without per-dataset tuning.
Offline indexing batches up to 16 human turns with a 35-word reply hint and clips individual human turns to 320 words in extraction prompts while leaving $\iraw$ intact; cards emit one to four entities and concise topics, while chains drop stopwords and sub-three-character tokens within $[2, \max(6, \min(16, \lfloor 0.15|\ianc|\rfloor))]$.
Online retrieval uses RRF $k=15$ over 160 candidates, PRF over top-three raw chunks and top-five anchors, and an 8,192-token ceiling; timeline notes apply cosine floors of 0.46 under $q_{\setminus P}$ or 0.48 otherwise, retaining up to 24 notes plus two siblings per top-six seed clearing $0.75\eta\, u_{a,\max}$.
Attribution triggers at $\tau_{\max}=0.56$ and $\Delta_{\mathrm{spk}}=0.08$; one-token routing uses 171--195 tokens in 28--35~ms, and schema extraction runs at \texttt{temperature=0.0} with a 384-token cap.

\begin{table}[b]
  \centering
  \caption{Write-once reuse of one frozen \texttt{Qwen3-4B} front-end (frozen model, store, and compiler) across seven readers (\emph{A}; $p_{\mathrm{self}}$: vs.\ self LoCoMo, 4/4 n.s.; \emph{Self}: self LME-S; $\dagger$: Holm $p<0.05$, 7/7 LoCoMo, 6/7 LME-S) and $2\times 2\times 2$ LME-S decoupling (\emph{B}; \emph{Calc}: date/arithmetic calculator; \emph{Front-End $\Delta$}: 4B$\to$8B shift at 4B / 8B reader; On$-$Off interaction +3.20~pp, 95\% CI [0.00, +6.40] at 4B reader; +1.60~pp at 8B).}
  \label{tab:reuse}
  \fontsize{7.4pt}{7.9pt}\selectfont
  \setlength{\tabcolsep}{2.7pt}
  \renewcommand{\arraystretch}{0.94}
  \begin{tabular}{@{}l r r@{\hspace{8.6pt}} r | r r@{\hspace{8.6pt}} r@{}}
    \toprule
    \multicolumn{7}{@{}l@{}}{\cellcolor{hdrtint}\textit{Panel A: Cross-Model Reuse of One Unified Frozen Qwen3-4B Front-End}} \\
    \multirow{2}{*}{\textbf{Reader Backbone}} & \multicolumn{3}{c|}{\textbf{LoCoMo (1,986)}} & \multicolumn{3}{c@{}}{\textbf{LongMemEval-S (500)}} \\
    \cmidrule(lr){2-4}\cmidrule(lr){5-7}
     & \textbf{$\leftarrow$4B} & \textbf{$\Delta$Raw} & \textbf{$p_{\mathrm{self}}$} & \textbf{$\leftarrow$4B} & \textbf{$\Delta$Raw} & \textbf{Self} \\
    \midrule
    Qwen3-1.7B               & 69.54 & +10.37\sig & \na[1.95em]   & 62.00 & +9.80\sig  & \na[1.95em]   \\
    \rowcolor{fourbtint} Qwen3-4B (builder) & 81.32 & +11.28\sig & \na[1.95em]   & 74.60 & +9.00\sig  & 74.60 \\
    Qwen3-8B                 & 83.28 & +11.13\sig & 0.745 & 75.20 & +11.00\sig & 77.40 \\
    Qwen3-14B                & 84.24 & +10.07\sig & 0.685 & 77.00 & +8.80\sig  & \na[1.95em]   \\
    Meta-Llama-3.1-8B        & \textbf{85.15} & +8.91\sig  & 0.503 & 75.60 & +5.40\sig  & 72.40 \\
    Gemma-3-12B-IT           & 83.53 & +12.84\sig & 0.897 & 77.20 & +7.20\sig  & 81.80 \\
    \texttt{gpt-4o-mini} API & 83.64 & +10.93\sig & \na[1.95em]   & \textbf{77.60} & +3.20            & \na[1.95em]   \\
    \midrule
    \multicolumn{7}{@{}l@{}}{\cellcolor{hdrtint}\textit{Panel B: LME-S Front-End $\times$ Reader Decoupling (500 Qs, Acc \%)}} \\
    \textbf{Front-End Config} & \multicolumn{2}{c}{\textbf{4B Reader}} & \multicolumn{1}{r}{\textbf{8B Reader}} & \multicolumn{1}{r|}{\textbf{Rdr $\Delta$}} & \multicolumn{2}{c@{}}{\textbf{Front-End $\Delta$}} \\
    \midrule
    4B Front-end (Calc On)  & \multicolumn{2}{c}{74.60} & \multicolumn{1}{r}{75.20} & \multicolumn{1}{r|}{+0.60} & \multicolumn{2}{c@{}}{--} \\
    \rowcolor{emtint} 8B Front-end (Calc On)  & \multicolumn{2}{c}{\textbf{77.00}} & \multicolumn{1}{r}{\textbf{77.40}} & \multicolumn{1}{r|}{+0.40} & \multicolumn{2}{c@{}}{\textbf{+2.40 / +2.20}} \\
    4B Front-end (Calc Off) & \multicolumn{2}{c}{73.20} & \multicolumn{1}{r}{72.60} & \multicolumn{1}{r|}{$-$0.60} & \multicolumn{2}{c@{}}{--} \\
    8B Front-end (Calc Off) & \multicolumn{2}{c}{72.40} & \multicolumn{1}{r}{73.20} & \multicolumn{1}{r|}{+0.80} & \multicolumn{2}{c@{}}{$-$0.80 / +0.60} \\
    \bottomrule
  \end{tabular}
\end{table}

\begin{table*}[t]
  \centering
  \caption{Controlled phase-level \texttt{w/o <Module>} ablations at \texttt{Qwen3-4B} and \texttt{8B} (\texttt{gpt-4o-mini} judge), paired with Phase~III sub-tool attribution. \emph{Gold}: \% answerable Qs keeping all gold turns in the final reader context (1,536 gold-annotated LoCoMo excluding 4 unlabeled official items; 470 LME-S); \emph{Read}: reader tokens/Q; $\Delta$: shift vs.\ full \sysname{}. Bottom panel reports each sub-tool's context-modifying active rate (\emph{Act}; full \texttt{D/A} funnel in Table~\ref{tab:controls}D), overall shift ($\Delta_{\mathrm{All}}$), and target-slice shift ($\Delta_{\mathrm{Tgt}}$) at 4B / 8B. $\dagger$: $p_{\mathrm{Holm}}<0.05$; $\ast$: raw $p=0.031$.}
  \label{tab:ablation}
  \fontsize{8.0pt}{8.4pt}\selectfont
  \setlength{\tabcolsep}{6.8pt}
  \renewcommand{\arraystretch}{0.92}
  \begin{tabular}{@{}w{l}{14.6em} w{r}{2.30em} w{r}{2.85em}@{\hspace{17.4pt}} w{r}{1.90em} w{r}{2.15em} w{r}{1.90em} w{r}{2.25em} | w{r}{2.30em} w{r}{2.85em}@{\hspace{17.4pt}} w{r}{1.90em} w{r}{2.15em} w{r}{1.90em} w{r}{2.25em}@{}}
    \toprule
    \multirow{2}{*}{\textbf{Variant}} & \multicolumn{6}{c|}{\textbf{LoCoMo Full (1,986 Qs)}} & \multicolumn{6}{c@{}}{\textbf{LongMemEval-S Full (500 Qs)}} \\
    \cmidrule(lr){2-7}\cmidrule(lr){8-13}
     & \textbf{All} & \textbf{$\Delta$} & \textbf{Gold} & \textbf{C1--4} & \textbf{Adv} & \textbf{Read} & \textbf{All} & \textbf{$\Delta$} & \textbf{Gold} & \textbf{TR} & \textbf{MS} & \textbf{Read} \\
    \midrule
    \multicolumn{13}{@{}l@{}}{\cellcolor{fourbtint}\textit{Compact Scale: Qwen3-4B (Alibaba, 4B)}} \\
    \rowcolor{emtint} \textbf{\sysname{} (Full)} & \textbf{81.32} & \na[2.45em] & \textbf{72.6} & \textbf{83.3} & \textbf{74.4} & 1,278 & \textbf{74.60} & \na[2.45em] & \textbf{92.1} & \textbf{63.9} & \textbf{66.9} & 1,761 \\
    \texttt{w/o Anchor Cards + Max-RRF}  & 74.72 & $-$6.60\sig  & 63.4 & 76.9 & 67.3 & 800   & 70.20 & $-$4.40\sig & 85.7 & 53.4 & 63.2 & 1,498 \\
    \texttt{w/o Routed Verifier Toolbox} & 72.00 & $-$9.32\sig  & 72.4 & 79.1 & 47.5 & 1,540 & 71.00 & $-$3.60\sig & \textbf{92.1} & 53.4 & 64.7 & 1,633 \\
    \textit{Ref.: Raw hybrid}            & 70.04 & $-$11.28\sig & 68.9 & 76.6 & 47.5 & 1,676 & 65.60 & $-$9.00\sig & 82.1 & 46.6 & 54.9 & 1,937 \\
    \midrule
    \multicolumn{13}{@{}l@{}}{\cellcolor{hdrtint}\textit{Mainstream Scale: Qwen3-8B (Alibaba, 8B)}} \\
    \rowcolor{emtint} \textbf{\sysname{} (Full)} & \textbf{83.59} & \na[2.45em] & \textbf{75.9} & \textbf{84.0} & \textbf{82.3} & 1,317 & \textbf{77.40} & \na[2.45em] & \textbf{91.1} & \textbf{71.4} & \textbf{68.4} & 1,741 \\
    \texttt{w/o Anchor Cards + Max-RRF}  & 77.14 & $-$6.45\sig  & 63.4 & 77.0 & 77.8 & 796   & 75.00 & $-$2.40     & 85.7 & 67.7 & 66.9 & 1,517 \\
    \texttt{w/o Routed Verifier Toolbox} & 74.32 & $-$9.26\sig  & 75.3 & 79.2 & 57.6 & 1,661 & 71.60 & $-$5.80\sig & \textbf{91.1} & 55.6 & 60.9 & 1,584 \\
    \textit{Ref.: Raw hybrid}            & 72.16 & $-$11.43\sig & 68.9 & 77.0 & 55.6 & 1,676 & 64.20 & $-$13.20\sig & 82.1 & 46.6 & 50.4 & 1,937 \\
  \end{tabular}\par\nointerlineskip
  \begin{tabular}{@{}w{l}{14.6em} w{c}{\dimexpr 3.35em+1\tabcolsep+2.4pt\relax} w{c}{\dimexpr 4.45em+1\tabcolsep+4.6pt\relax} w{c}{\dimexpr 5.55em+2\tabcolsep+10.4pt\relax} | w{c}{\dimexpr 3.35em+1\tabcolsep+2.4pt\relax} w{c}{\dimexpr 4.45em+1\tabcolsep+4.6pt\relax} w{c}{\dimexpr 5.55em+2\tabcolsep+10.4pt\relax}@{}}
    \midrule
    \multicolumn{7}{@{}l@{}}{\cellcolor{hdrtint}\textit{Phase~III Toolbox Sub-Module Attribution (4B / 8B): Active Query Rate, Overall Shift, and Target-Slice Impact}} \\
    \textbf{Ablated Sub-Tool} & \textbf{Act (\%)} & \textbf{$\Delta_{\mathrm{All}}$ (pp)} & \textbf{$\Delta_{\mathrm{Tgt}}$ (pp)} & \textbf{Act (\%)} & \textbf{$\Delta_{\mathrm{All}}$ (pp)} & \textbf{$\Delta_{\mathrm{Tgt}}$ (pp)} \\
    \cmidrule(lr){2-4}\cmidrule(lr){5-7}
    \texttt{w/o Temporal Grounding (T)}    & 23.0 / 19.3 & $-$3.88$^\dagger$/$-$3.83$^\dagger$ & Temp: $-$24.6$^\dagger$/$-$22.7$^\dagger$ & 29.6 / 32.6 & $-$1.40 / $-$1.80 & TR: $-$6.0 / $-$6.8 \\
    \texttt{w/o Participant Guard (P)}     & 91.3 / 91.3 & $-$5.54$^\dagger$/$-$5.54$^\dagger$ & Adv: $-$27.4$^\dagger$/$-$25.3$^\dagger$  & 0.0 / 0.0   & \textit{0/500 active} & \textit{single-user} \\
    \texttt{w/o Symbolic Calculator (D/A)} & 1.5 / 1.3   & $-$0.30$^\ast$ / 0.00 & Act: $-$20.0$^\ast$/0.0 & 24.8 / 31.0 & $-$1.40/$-$4.20$^\dagger$ & Act: $-$5.6/$-$13.6$^\dagger$ \\
    \bottomrule
  \end{tabular}
\end{table*}

\paragraph{Metrics and Statistical Testing}
All predictions, including Category~5 refusals, are graded by \texttt{gpt-4o-mini-2024-07-18} at zero temperature with deterministic caching in December 2026 via LongMemEval's official script~\cite{longmemeval2024} and the standard LoCoMo LLM-as-a-Judge protocol~\cite{mtbench2023,mem02025,lightmem2025,simplemem2026}.
We also report \emph{All-Gold} recall, measuring whether every gold parent turn appears via any retrieved chunk, alongside dual-stage tokens and strict serial latency.
Paired significance uses exact two-sided McNemar tests~\cite{mcnemar1947} with Holm--Bonferroni correction~\cite{holm1979} within each main table, labeling unadjusted tests raw, plus 10,000-resample conversation-clustered bootstrapping across the 10 LoCoMo histories.
Controlled ablations share cached reader predictions on byte-identical prompts to eliminate sampling noise.

\subsection{Main Results (RQ1 \& RQ2)}
\label{sec:main_res}

\paragraph{1. Why Existing Memory Systems Trail Raw Retrieval on Smaller Models}
Across all ten settings in Tables~\ref{tab:overall_main}--\ref{tab:cat_main}, the five external memory systems trail raw-turn hybrid retrieval in \textbf{39 of 50 comparisons}, including \textbf{all 20 on LongMemEval-S} at 5/5 per backbone.
Within Qwen3 on LoCoMo, regressions below raw retrieval intensify monotonically as size drops: 2/5 systems lag at 14B and 8B, 3/5 at 4B, and \textbf{5/5 at 1.7B}.
Across the three 1.7B--4B Qwen3 settings, 13 of 15 comparisons regress, with every baseline trailing at least twice.
Three failure patterns recur: summary and pruning stores such as LightMem and Mem0 drop verbatim assistant details, multi-step planners such as SimpleMem execute 6.8--7.9 calls per query creating long error-prone chains, and SeCom or HippoRAG~2 inject prompt noise and 4--9 output truncations versus 0--1 for \sysname{}.
By offloading storage, retrieval, and verification, \sysname{} beats raw retrieval in \textbf{all ten settings} by +2.20 to +13.20~pp.
End-to-end \texttt{Qwen3-4B} reaches \textbf{81.32\%} on LoCoMo and \textbf{74.60\%} on LongMemEval-S, beating the strongest external 8B baseline, \texttt{Llama-3.1-8B} \texttt{+BGE} at 79.25\% and 73.00\%, by +2.07 and +1.60~pp; table $\dagger$ markers test same-backbone pairs only.

\begin{table}[b!]
  \centering
  \caption{Mechanism controls on \texttt{Qwen3-8B} LME-S (500 Qs) and calculator funnel. \emph{A--B} share Table~\ref{tab:ablation}'s Phase~III-off base (\emph{UserR}/\emph{AsstR}: user/assistant recall; \emph{Gold}: 470-Q All-Gold; \emph{Bld}: M tokens); \emph{C} runs Phase~III on (\emph{R+C}: amortized router+compiler tokens/Q); \emph{D}: symbolic calculator (\texttt{D/A}) funnel (\% of Qs; \emph{Apply} includes calendar hints).}
  \label{tab:controls}
  \fontsize{7.2pt}{7.6pt}\selectfont
  \setlength{\tabcolsep}{4.0pt}
  \renewcommand{\arraystretch}{0.85}
  \begin{tabular}{@{}l rrrrr@{}}
    \toprule
    \multicolumn{6}{@{}l@{}}{\cellcolor{hdrtint}\textit{Panel A: Representation \& Fusion (Phase~III Off, matches Table~\ref{tab:ablation})}} \\
    \textbf{Variant} & \textbf{UserR} & \textbf{AsstR} & \textbf{Gold} & \textbf{SSA} & \textbf{Acc} \\
    \midrule
    Raw only (\texttt{w/o Anc.}) & 90.0 & 92.6 & 85.7 & 92.9 & 68.20 \\
    Key Merging (single-idx) & 91.6 & 92.6 & 87.7 & 92.9 & 68.40 \\
    Dual-View Sum & 93.0 & 75.9 & 87.5 & 82.1 & 71.80 \\
    Dual-View Mean & 92.9 & \textbf{94.4} & 89.6 & \textbf{96.4} & \textbf{72.20} \\
    \rowcolor{emtint} \textbf{Dual-View Max (Ours)} & \textbf{94.8} & 92.6 & \textbf{91.1} & 94.6 & 71.60 \\
    \midrule
    \multicolumn{6}{@{}l@{}}{\cellcolor{hdrtint}\textit{Panel B: Offline Anchor Policy (Phase~III Off, same 8B builder)}} \\
    \textbf{Policy} & \textbf{Gold} & \textbf{AsstR} & \textbf{SSA} & \textbf{Bld(M)} & \textbf{Acc} \\
    \midrule
    \rowcolor{emtint} \textbf{Human-only (Ours)} & \textbf{91.1} & 92.6 & \textbf{94.6} & \textbf{27.4} & 71.60 \\
    All-turn (human+asst) & 90.2 & \textbf{94.4} & 92.9 & 64.5 & \textbf{72.00} \\
    \midrule
    \multicolumn{6}{@{}l@{}}{\cellcolor{hdrtint}\textit{Panel C: Symbolic Calculator Controls (Phase~III On)}} \\
    \textbf{Control Variant} & \textbf{Calls} & \textbf{R+C} & \textbf{TR} & \textbf{MS} & \textbf{Acc} \\
    \midrule
    EasyMem \texttt{w/o Calc (D/A)} & 1.00 & 177 & 60.9 & 60.9 & 73.20 \\
    \rowcolor{emtint} \textbf{EasyMem Full (Ours)} & 1.45 & 740 & \textbf{71.4} & \textbf{68.4} & \textbf{77.40} \\
    \texttt{w/o Role-Sel.\ View} & 1.45 & 1,033 & 70.7 & 67.7 & 77.00 \\
    +BGE Reranker (Calc Off) & 1.00 & 0 & 45.1 & 50.4 & 65.20 \\
    +BGE Reranker + same Calc & 1.45 & 539 & 57.1 & 61.7 & 70.40 \\
    \midrule
    \multicolumn{6}{@{}l@{}}{\cellcolor{hdrtint}\textit{Panel D: Symbolic Calculator (D/A) Funnel (\% of Qs; Excl.\ Router)}} \\
    \textbf{Model (Dataset)} & \textbf{Route} & \textbf{Call} & \textbf{JSON} & \textbf{Pass} & \textbf{Apply} \\
    \midrule
    4B (LME-S, 500) & 39.4 & 39.4 & 39.2 & 23.4 & 24.8 \\
    8B (LME-S, 500) & 45.0 & 45.0 & 45.0 & 30.2 & 31.0 \\
    4B / 8B (LoCoMo) & 3.2/3.1 & 3.1/2.8 & 3.1/2.8 & 1.5/1.3 & 1.5/1.3 \\
    \bottomrule
  \end{tabular}
\end{table}

\begin{table*}[t!]
  \centering
  \caption{Qualitative failure-and-recovery traces on \texttt{Qwen3-4B} LongMemEval-S separating quoted model outputs, system execution traces, and concise error notes. Blue and amber badges match Figure~\ref{fig:arch}'s zero-LLM vs.\ small-LLM division; red and green spans mark errors and verified recoveries.}
  \label{tab:casestudy}
  \fontsize{7.5pt}{8.4pt}\selectfont
  \setlength{\tabcolsep}{4.8pt}
  \renewcommand{\arraystretch}{1.05}
  \begin{tabular}{@{} >{\raggedright\arraybackslash}p{6.55cm} >{\raggedright\arraybackslash}p{6.55cm} >{\raggedright\arraybackslash}p{4.02cm} @{}}
    \toprule
    \textbf{Baseline \& Ablation Failure (\texttt{4B})} & \textbf{\sysname{} Retrieval \& Verifier Trace (\texttt{4B})} & \textbf{\sysname{} Answer (\texttt{4B})} \\
    \midrule
    \multicolumn{3}{@{}>{\columncolor{hdrtint}}p{\dimexpr 6.55cm+6.55cm+4.02cm+4\tabcolsep\relax}@{}}{%
      \rule{0pt}{2.0ex}\hspace{2pt}\textbf{Case 1 \textbar\ SSA} (\texttt{71a3fd6b}): \emph{``What is the Speyer tourism board phone number you provided earlier?''} \hfill \textbf{Gold:} \texttt{+49 (0) 62 32 / 14 23 - 0}\hspace{2pt}} \\
    \addlinespace[1.0pt]
    \xmark\ \textbf{LightMem}: \hlerr{``specific number is not included''} (\texttt{user\_only}).\newline
    \xmark\ \textbf{Mem0}: \hlerr{``I don't have access''} (phone digits absent from retrieved facts).
      & \tagblu{Retrieve} Immutable $\iraw$ + Max-RRF recovers verbatim reply (0 penalty).\newline
        \tagorg{Route: S} Skips symbolic calculator directly (1 reader call).
      & \cmark\ ``\hlok{{\fontsize{6.8pt}{7.5pt}\selectfont\texttt{+49 (0) 62 32 / 14 23 - 0}}}.'' \\
    \midrule
    \multicolumn{3}{@{}>{\columncolor{hdrtint}}p{\dimexpr 6.55cm+6.55cm+4.02cm+4\tabcolsep\relax}@{}}{%
      \rule{0pt}{2.0ex}\hspace{2pt}\textbf{Case 2 \textbar\ TR} (\texttt{f0853d11}): \emph{``How many days passed between `Walk for Hunger' and `Coastal Cleanup'?''} \hfill \textbf{Gold:} \texttt{14 days}\hspace{2pt}} \\
    \addlinespace[1.0pt]
    \xmark\ \textbf{LightMem / Mem0 / Raw / w/o Calc}: all four retrieve \texttt{Feb 21} and \texttt{Mar 7}, but miscount the 14-day gap as \hlerr{``17 days''}.
      & \tagorg{Route: D} $\to$ {\fontsize{6.8pt}{7.5pt}\selectfont\texttt{interval\_between([E3:\,2023-02-21],\allowbreak\,[E14:\,2023-03-07])}}\newline
        \tagblu{Verify} Calendar interval kernel proves \hlok{exact 14 days}.
      & \cmark\ ``Subtracting the dates, \hlok{14 days} had passed.'' \\
    \midrule
    \multicolumn{3}{@{}>{\columncolor{hdrtint}}p{\dimexpr 6.55cm+6.55cm+4.02cm+4\tabcolsep\relax}@{}}{%
      \rule{0pt}{2.0ex}\hspace{2pt}\textbf{Case 3 \textbar\ MS} (\texttt{gpt4\_731e37d7}): \emph{``How much total money did I spend on attending workshops in the last four months?''} \hfill \textbf{Gold:} \texttt{\$720}\hspace{2pt}} \\
    \addlinespace[1.0pt]
    \xmark\ \textbf{LightMem/Mem0/Raw}: \hlerr{``\$700''} / \hlerr{``\$520''} / \hlerr{``\$260''} (omit items).\newline
    \xmark\ \textbf{w/o Calc}: finds all 3 but sums ``\$500+\$200+\$20 = \hlerr{\$740}''.
      & \tagorg{Route: A} $\to$ {\fontsize{6.9pt}{7.6pt}\selectfont\texttt{sum([E4:\,20], [E7:\,200], [E11:\,500])}}\newline
        \tagblu{Verify} AST kernel proves \hlok{20+200+500 = 720 USD}.
      & \cmark\ ``Adding these amounts \dots\ Final answer: \hlok{\$720}.'' \\
    \bottomrule
  \end{tabular}
\end{table*}

\paragraph{2. Where Gains Concentrate}
With \texttt{Qwen3-4B}, temporal and adversarial items account for \textbf{194 of 224 net additional correct answers} over raw retrieval on LoCoMo, covering 74 temporal and 120 adversarial gains.
On LongMemEval-S, temporal and multi-session items likewise contribute \textbf{39 of 45 net gains}, covering 23 temporal and 16 multi-session recoveries, or nearly 87\% on both benchmarks.
On assistant-origin SSA items, verbatim $\iraw$ holds \sysname{} at 89.3--94.6\% across all four backbones, whereas user-only LightMem and Mem0 drop to 1.8--25.0\%.
On 4B LongMemEval-S, raw retrieval and \sysname{} tie on SSA at 51 of 56 items.
Preserving verbatim replies therefore explains \sysname{}'s edge over LightMem, where \sysname{} also leads by +8.78 to +15.09~pp across all non-SSA items (raw $p \le 1.40\times 10^{-3}$), while offloading temporal and multi-session reasoning drives its +9.00~pp lift over raw retrieval.

\paragraph{3. Cross-Family Significance and Temporal Leadership}
On LoCoMo, \sysname{} wins all 42 same-backbone pairs by +5.29 to +9.72~pp over each backbone's strongest external baseline (Holm $p \le 2.69\times 10^{-7}$), and all 42 Category~1--4 pairs remain significant with positive clustered 95\% bootstrap intervals.
On LongMemEval-S, \sysname{} wins 26 of 28 Holm-adjusted comparisons with two nonsignificant pairs on \texttt{Llama-3.1-8B}, reaching 81.80\% on \texttt{Gemma-3-12B-IT}, and beats every backbone's strongest external temporal baseline by \textbf{+5.3 to +24.8~pp}.
Enabling Phase~III lifts overall LongMemEval-S accuracy by +3.60~pp at 4B and +5.80~pp at 8B (both Holm $p \le 1.02\times 10^{-2}$).
Slice tests confirm significant double-digit temporal gains at both scales and a significant +7.5~pp multi-session gain at 8B, while 4B's +2.3~pp multi-session lift is nonsignificant.

\paragraph{4. Cross-Family Capability Boundary on \texttt{Llama-3.1-8B}}
On \texttt{Llama-3.1-8B} LongMemEval-S, \sysname{} beats all five official memory baselines by +6.40 to +50.00~pp, leads temporal reasoning by +5.3~pp, and stays statistically indistinguishable from \texttt{+BGE} overall at 72.40\% versus 73.00\% ($p=0.856$).
Observable clues include 60.0\% calculator triggering with nine router and eight compiler JSON parse failures versus 39.4--45.0\% and zero to one on Qwen3 and Gemma.
Swapping in our frozen \texttt{Qwen3-4B} front-end replaces indexing, routing, and extraction together, lifting \texttt{Llama-3.1-8B} past \texttt{+BGE} to \textbf{75.60\%} in Table~\ref{tab:reuse} and motivating the decoupling audit next.

\section{In-Depth Analysis}
\label{sec:analysis}

\subsection{Cross-Model Reuse and Decoupling (RQ3)}
\label{sec:reuse}

Because \sysname{} stores verbatim turns alongside verified anchors and compiles fresh grounded contexts per query, one frozen \texttt{Qwen3-4B} front-end comprising model, offline store, and online compiler transfers across readers without rebuilding.
Table~\ref{tab:reuse}A evaluates this frozen front-end across seven readers including 4B itself and \texttt{gpt-4o-mini}.
On LoCoMo, it lifts all seven readers by +8.91 to +12.84~pp over raw hybrid retrieval and matches all four tested self-built front-ends ($p \ge 0.503$).
On LongMemEval-S, it improves every reader over raw retrieval by +3.20 to +11.00~pp, with six passing Holm correction.
Relative to dedicated self-built front-ends, transfer is directional: \texttt{Llama-3.1-8B} climbs +3.20~pp from 72.40\% to \textbf{75.60\%}, whereas stronger builders \texttt{Qwen3-8B} and \texttt{Gemma-3-12B-IT} move from 77.40\% and 81.80\% to 75.20\% and 77.20\%, showing reuse avoids rebuilding while stronger dedicated front-ends can still add headroom.

\paragraph{Decoupling Front-End vs.\ Reader Burden}
Table~\ref{tab:reuse}B crosses 4B and 8B front-ends against 4B and 8B readers with the symbolic calculator on or off on LongMemEval-S.
Starting from full 4B with the calculator on at 74.60\%, upgrading only the reader to 8B raises accuracy by +0.60~pp to 75.20\%, upgrading only the front-end raises it by +2.40~pp to \textbf{77.00\%}, and upgrading both reaches 77.40\% for +2.80~pp.
With the calculator off on the 4B reader, the 8B front-end scores 0.80~pp lower at $p = 0.720$, producing a \textbf{+3.20~pp On$-$Off interaction} at the 4B reader with a paired 95\% bootstrap interval of [0.00, +6.40]~pp.
Fixing the 8B reader shows the same direction at +1.60~pp without reaching significance alone, and full LoCoMo, where the calculator applies to under 2\% of queries, shifts minimally from 81.32\% to 81.12\% ($p = 0.856$).
We next isolate extraction alone by swapping only the JSON extractor to 8B on all 197 4B-routed queries.
Parse failures drop from one to zero, verified tables rise from 117 to 127, and accuracy reaches 75.40\%, adding four net correct answers for +0.80~pp overall and +2.03~pp across the routed slice ($p = 0.541$).
Across these controls, allocating extra capacity to the active front-end consistently produces larger observed gains than enlarging the reader alone whenever symbolic compilation is enabled.

\begin{figure*}[t!]
  \centering
  \includegraphics[width=0.98\textwidth,trim=0pt 4pt 0pt 4pt,clip]{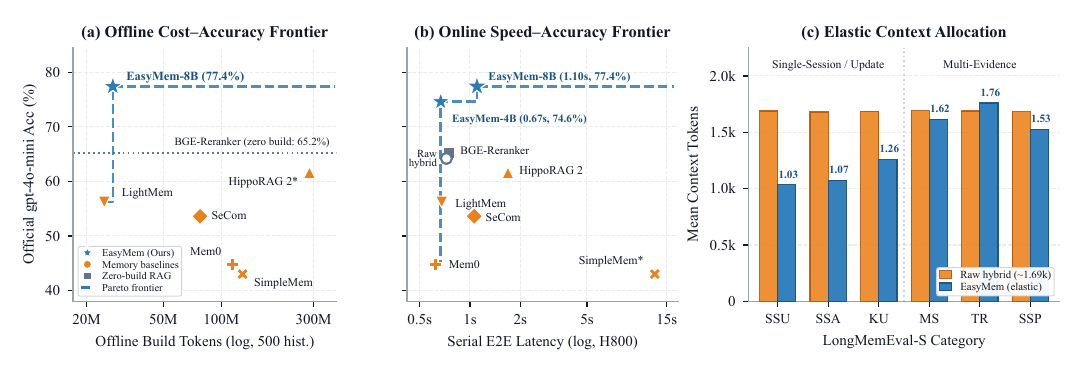}
  \caption{Efficiency frontiers and elastic allocation on LongMemEval-S (500 Qs). (a) \emph{Offline build (\texttt{Qwen3-8B})}: \sysname{} anchors the Pareto corner (27.4M total build tokens, 77.4\%), leading zero-build \texttt{+BGE} (reference off log axis) by +12.2~pp and LightMem by +21.2~pp. (b) \emph{Serial latency (1$\times$H800, \texttt{concurrency=1}, 100-Q timing vs.\ 500-Q acc.; 8B baselines; SimpleMem$^*$ adds 500-Q retrieval to 100-Q gen.)}: \sysname{}-4B (0.669~s) matches LightMem-8B at +18.4~pp higher accuracy; \sysname{}-8B (1.101~s) leads the Pareto peak. (c) \emph{Elastic scaling (8B context before prompt headers)}: trims simple lookups to 1.03k--1.26k vs.\ 1.69k raw hybrid while giving 1.62k--1.76k ($\approx$1.5$\times$ simple lookups) to multi-session and temporal queries.}
  \Description{Three-panel efficiency and mechanism figure on LongMemEval-S. Panel a plots offline build tokens against accuracy on Qwen3-8B showing EasyMem at 77.4 percent in the top-left Pareto corner. Panel b plots strict serial end-to-end latency on one H800 against accuracy comparing EasyMem-4B and EasyMem-8B against Qwen3-8B external baselines. Panel c shows mean reader context tokens across six query categories compared against fixed raw hybrid retrieval.}
  \label{fig:mech}
\end{figure*}

\subsection{Ablations and Mechanism Controls (RQ4)}
\label{sec:ablations}

\paragraph{Dual-View Retrieval and Post-Retrieval Error Attribution}
Table~\ref{tab:ablation} reveals complementary phase gains across benchmarks.
On \texttt{Qwen3-4B}, LoCoMo moves from 70.04\% raw to 72.00\% without Phase~III and 81.32\% full, pointing mainly to post-retrieval grounding, whereas LongMemEval-S climbs from 65.60\% to 71.00\% and 74.60\%, combining dual-view retrieval and verification.
Removing anchors and max-RRF cuts \emph{All-Gold} recall by up to 12.5~pp on LoCoMo and 6.4~pp on LongMemEval-S, dropping accuracy by 6.45--6.60~pp and 2.40--4.40~pp across both scales; over \texttt{+BGE} on LongMemEval-S, \sysname{} lifts recall by over 13~pp with shorter reader prompts.
On the 470 answerable LongMemEval-S queries without Phase~III, \texttt{Qwen3-4B} retrieves all gold turns on 92.1\% of queries, but \textbf{82.0\% of remaining answerable errors} still occur with complete evidence; \texttt{Qwen3-8B} mirrors this at 91.1\% coverage with \textbf{79.1\% post-retrieval errors}.
Enabling Phase~III holds LongMemEval-S coverage fixed while net reducing covered answerable errors by 16 at 4B, out of +18 net overall, and 29 at 8B, lifting overall accuracy by +3.60~pp at 4B and +5.80~pp at 8B (both Holm $p \le 0.010$).
On LoCoMo, participant partitioning shifts final prompt coverage slightly by 0.2--0.6~pp under budget.

\paragraph{Toolbox Decomposition, Elastic Stopping, and PRF}
Table~\ref{tab:ablation}'s bottom panel dissects Phase~III's three sub-tools via single-factor ablations, whose effects interact rather than summing linearly.
On LoCoMo, removing participant guard \texttt{P} lowers accuracy by 5.54~pp at both scales, cutting adversarial refusal by 25.3--27.4~pp and inflating reader tokens by 24.2--29.6\%, while staying inactive on all 500 single-user LongMemEval-S queries.
Removing temporal grounding \texttt{T} slashes LoCoMo temporal accuracy by 22.7--24.6~pp and overall accuracy by 3.83--3.88~pp, while lowering LongMemEval-S temporal accuracy by 6.0--6.8~pp.
Removing calculator \texttt{D/A} lowers 4B LoCoMo by 0.30~pp, or +20.0~pp across 30 active items with six wins and zero losses, while staying neutral on 8B.
Table~\ref{tab:controls}D traces the \texttt{D/A} funnel on LongMemEval-S: 4B and 8B invoke extraction on 39.4\% and 45.0\% of queries, matching 1.39 and 1.45 full calls/Q, while axioms filter roughly a third via $\bot$-fallback to apply verified tables or calendar hints on 24.8\% and 31.0\%.
This lifts 8B by +4.20~pp overall and +13.55~pp across 155 active queries with 28 wins versus 7 losses.
On 8B retrieval controls, fixed 2k budgets inflate reader tokens by 49.0\% on LoCoMo and 21.9\% on LongMemEval-S without gains ($p_{\mathrm{Holm}} \ge 0.58$), while symmetric PRF adds +2.2~pp \emph{All-Gold} recall on LongMemEval-S and cuts LoCoMo adversarial traps from 10.5\% to 8.1\%.

\paragraph{Calculator Portability, Fusion Fairness, and Anchor Policy}
Table~\ref{tab:controls} audits \texttt{Qwen3-8B} LongMemEval-S choices under Table~\ref{tab:ablation}'s Phase~III-off base in Panels~A--B and Phase~III-on in Panel~C.
In Panel~C, bolting the identical router, temporal aligner, and symbolic calculator onto \texttt{+BGE} lifts it by +5.20~pp from 65.20\% to 70.40\%, but \sysname{} maintains a \textbf{+7.00~pp lead} at 77.40\% (both raw McNemar $p \le 3.7\times 10^{-4}$).
Gains thus require lossless dual-view retrieval alongside verification rather than a standalone calculator.
Omitting the role-selective compiler view inflates compiler prompt tokens by 51.9\%, from 563 to 856 after excluding 177 shared router tokens/Q, without accuracy gain.
In Panel~A, internal Phase~III-off \texttt{Raw only} retains PRF and elastic stopping and scores 68.20\% versus Table~\ref{tab:cat_main}'s 64.20\% external raw hybrid.
\texttt{Dual-View Max} leads every representation in \emph{All-Gold} recall at 91.1\% and user recall at 94.8\%, beating single-index \texttt{Key Merging}~\cite{longmemeval2024} by +3.4~pp recall and +3.20~pp accuracy.
Among dual-view operators, \texttt{Sum} cuts assistant recall to 75.9\% and slashes SSA accuracy by 12.5~pp with seven wins versus zero losses at raw $p = 0.016$, while \texttt{Mean} trails on \emph{All-Gold} and user recall; pre-Phase~III overall accuracy stays statistically tied across \texttt{Max}, \texttt{Sum}, and \texttt{Mean} at $p \ge 0.76$.
In Panel~B, human-only anchoring cuts build tokens by 57.5\% over all-turn anchoring while achieving higher \emph{All-Gold} recall and SSA accuracy with no significant overall accuracy difference ($p = 0.908$).

\paragraph{Qualitative Walkthrough}
Table~\ref{tab:casestudy} traces three \texttt{Qwen3-4B} LongMemEval-S recoveries: immutable $\iraw$ restores the verbatim phone number missed by LightMem and Mem0 in one pass, while verified calendar and AST kernels fix \texttt{w/o Calc}'s 17-day date miscount and \$740 mis-sum.

\subsection{Efficiency, Serial Latency, and Stability (RQ5)}
\label{sec:eff}

\paragraph{Compute Reallocation and Dual-Stage Token Cost}
On LoCoMo (Table~\ref{tab:overall_main}), \sysname{} halves LightMem's build and query tokens at 4B and 8B and runs faster serially at 0.451~s on 4B and 0.625~s on 8B versus 0.744~s on LightMem-8B.
On LongMemEval-S (Table~\ref{tab:cat_main}, Figure~\ref{fig:mech}(a)), 500-history build tokens of 27.4--27.9M, or 21.1--23.8M deduplicated across shared sessions while HippoRAG~2 caches OpenIE, stay 2.6--10.5$\times$ below SeCom through HippoRAG~2 and within 15\% of LightMem at over +20~pp higher accuracy.
Online, \sysname{}-4B reallocates compute cleanly: it trims final reader input by 9.1\% below raw hybrid, from 1,937 to 1,761 tokens, while investing 2,462 total online tokens across routing and conditional extraction for +9.00~pp.

\paragraph{Strict Serial Latency and Disk Footprint}
Measured serially at \texttt{concurrency=1} on one H800 over 100--200 queries alongside 500-Q accuracy with 8B external baselines (Figure~\ref{fig:mech}(b)), zero-LLM retrieval takes 24.1~ms on LongMemEval-S and 25.7~ms on LoCoMo, 4.4$\times$ faster than LightMem and 40$\times$ faster than HippoRAG~2, while routing adds 28--35~ms.
End-to-end on LongMemEval-S, \sysname{}-4B averages 1.39 full calls in \textbf{0.669~s}, matching LightMem-8B's 0.678~s at +18.40~pp higher accuracy while outpacing Raw-8B, \texttt{+BGE}-8B, and SeCom-8B by up to 0.39~s.
\sysname{}-8B averages 1.45 full calls in \textbf{1.101~s} with 2.5$\times$ fewer query tokens than SeCom, ahead of HippoRAG~2 at 1.686~s and SimpleMem at 12.734~s, at \textbf{2.95--2.97~MB} per history.

\paragraph{Elastic Allocation and Hyperparameter Stability}
Figure~\ref{fig:mech}(c) tracks elastic context tokens before fixed prompt headers: simple lookups shrink 25--39\% below raw hybrid, from 1.69k to 1.03k--1.26k, while multi-session and temporal queries use 1.62k--1.76k, roughly 1.5$\times$ \sysname{}'s own simple lookups.
On \texttt{Qwen3-8B}, sweeping $\eta \in [0.20, 0.30]$ stays within 1.60~pp peaking at 0.25, $k \in [10, 60]$ shows zero drift, and attribution sweeps vary within 0.40~pp ($p \ge 0.25$).

\section{Conclusion}
\label{sec:conclusion}

Effective long-term memory for smaller local models depends on where neural capacity is spent.
Our findings yield three principles: deterministic modules should own verbatim retention, missing-view-fair fusion, and verifiable temporal, speaker, and arithmetic checks; the local model should handle bounded anchoring, one-token routing, conditional extraction, and single-pass reading; and extra capacity pays off most on the active front-end before enlarging the reader.
Across ten open-weight settings, this division turns widespread regressions into +2.2--13.2~pp gains over raw retrieval, reaching up to 84.6\% on LoCoMo and 81.8\% on LongMemEval-S.
Even \texttt{Qwen3-4B} beats every evaluated 8B external baseline in 0.67~s while transferring one frozen front-end across seven readers.
Code and verification scripts are publicly available at \url{https://github.com/Beichen-Hg/EasyMem}.

\section*{Limitations}
First, \sysname{} assumes text dialogues with speaker labels and timestamps; multimodal or timestamp-free logs remain future work.
Second, our 1.7B--4B subset covers only Qwen3, and structured-output sensitivity on other backbones such as \texttt{Llama-3.1-8B} in Section~\ref{sec:main_res} affects self-built routing and extraction.
Third, deterministic axioms reject ungrounded operands and dates but cannot verify semantic event selection.
Fourth, \texttt{gpt-4o-mini} judging can diverge from human judgment on borderline items, and H800 serial timings do not measure consumer edge hardware.

\clearpage
\bibliographystyle{ACM-Reference-Format}
\balance
\bibliography{references}

\end{document}